\documentclass[a4paper,fleqn]{cas-dc}

\usepackage{microtype}
\usepackage{amsmath,amssymb,bm}
\usepackage{adjustbox}
\usepackage{float}
\usepackage{placeins}
\usepackage{subcaption}
\usepackage{xcolor}
\usepackage[numbers,sort&compress]{natbib}
\usepackage{booktabs}
\usepackage{multirow}
\usepackage{graphicx}
\usepackage[normalem]{ulem}
\useunder{\uline}{\ul}{}
\usepackage{xurl}
\usepackage{svg}

\hypersetup{
    colorlinks=true,
    linkcolor=blue,
    citecolor=blue,
    urlcolor=blue
}

\graphicspath{{figures/}}

\begin{document}
\let\WriteBookmarks\relax
\def\floatpagepagefraction{1}
\def\textpagefraction{.001}

\shorttitle{Phase2Patch denoising of LDH videos}
\shortauthors{Y. Ou et~al.}

\title[mode=title]{
Phase2Patch: Self-Supervised Denoising via Cardiac Quasi-Periodicity in Retinal and Choroidal Laser Doppler Holography
}

\author[inst1]{Yangxufeng Ou}
\fnmark[1]
\ead{oyangxufeng@gmail.com}
\author[inst1, inst2]{Marius Dubosc}[orcid=0009-0007-7428-2417]
\fnmark[1]
\ead{mariusdubosc@gmail.com}
\author[inst1]{Xiaomi Zhou}
\author[inst2]{Edwin Carlinet}
\author[inst2]{Nicolas Boutry}
\author[inst2]{Thierry Géraud}
\author[inst1]{Michael Atlan}

\affiliation[inst1]{organization={Langevin Institute, ESPCI Paris, Universit\'e PSL, CNRS},
            city={Paris},
            postcode={75005},
            country={France}}
\affiliation[inst2]{organization={EPITA Research Laboratory (LRE)},
city={Le Kremlin-Bicêtre},
postcode={94270},
country={France}
}

\fntext[1]{Both authors contributed equally to this work.}

\begin{abstract}
Laser Doppler Holography (LDH) is an emerging interferometric imaging technique of the choroid and the retina, that captures the dynamic behavior of blood flow with high temporal resolution, enabling quantitative assessment of retinal hemodynamics. It relies on a high acquisition frame rate (37 kHz) with a low exposure time, making each individual rendered frames strongly subjected to noise. This disturbs vascular signals and their analysis, especially for small vessels, which may be hardly visible with a signal almost indiscernible from the noise. Denoising would therefore allow better visualization of the vasculature and better quantitative analysis of its hemodynamics, but existing unsupervised deep denoising methods struggle with the spatiotemporal dependency of the noise, while more conventional filtering/averaging-based methods struggle to achieve a satisfactory balance between denoising performance and vascular signal preservation. Therefore, we propose Phase2Patch, the first method designed to denoise LDH videos of the choroid and the retina, by exploiting the quasi-periodic nature of cardiovascular signals. By training the model to predict target pixels using phase-matched donor patches from other cycles, it learns to
denoise without any clean reference image, while preserving the variations specific to each cardiac cycle. To assess this preservation, we further introduce a new evaluation framework that quantifies how well the waveforms are preserved after denoising. Experimental results show that the proposed method achieves a better balance between denoising performance and information preservation than other methods.

\end{abstract}

\begin{keywords}
laser Doppler holography \sep self-supervised denoising
\sep retinal and choroidal vessels \sep cardiac waveform preservation
\sep quasi-periodic signals \sep Phase2Patch
\end{keywords}

\maketitle

\section{Introduction}
\label{sec:intro}

Laser Doppler holography (LDH) is a non-invasive, full-field optical
blood-flow imaging
technique~\cite{simonutti2010ophthalmoscopy,magnain2014holographic}. It enables dynamic in vivo imaging of the retina and choroid vasculature ~\cite{puyo2018ldh, puyo2019choroid}, with a temporal resolution of a
few milliseconds~\cite{puyo_spatial}. Such a high temporal resolution
is sufficient to resolve rapid blood-flow changes within a cardiac
cycle and to obtain waveforms from a large number of retinal and
choroidal vessels~\cite{puyo2019waveform}. These spatially resolved
waveforms may provide useful biomarkers for the diagnosis and
monitoring of ocular and systemic vascular diseases.

This high temporal resolution, however, comes at the cost of a
signal-to-noise ratio. To resolve changes within a cardiac cycle, the
Doppler power spectrum at each instant must be estimated from data
acquired over a short time window. Under coherent illumination, the
light backscattered by the fundus forms a random speckle
field~\cite{goodman2007speckle}, and a stable estimate of its Doppler
power requires sufficient averaging. The amount of data available
within a short window is limited, while the laser power illuminating
the fundus is constrained for ocular safety. Consequently, power
Doppler videos exhibit strong fluctuations that can obscure weak
vessels and complicate waveform analysis. These fluctuations are
signal-dependent, becoming stronger where the local Doppler power is
high, and are spatially correlated over neighbouring pixels.

The aim of this study is to denoise LDH videos without clean
references while preserving their blood-flow dynamics as faithfully
as possible. Vascular signals are quasi-periodic:
successive cardiac cycles share a reproducible waveform but are not
identical, and individual cycles may contain genuine physiological
variations. Denoising should therefore preserve both the common
cardiac waveform and meaningful beat-to-beat differences. A method that produces visually clean vessels but replaces every cycle with the average waveform would remove part of the information that high-speed LDH is intended to measure.

Speckle reduction in digital holography has focused on improving
individual amplitude and phase reconstructions. Bianco
et al.~\cite{bianco2018speckle} highlight multi-look averaging followed
by BM3D for amplitude images and report that two-dimensional windowed
Fourier filtering achieved the lowest phase error in their simulated
benchmark. Montresor et al.~\cite{montresor2020holodenoise} trained on
simulated pairs of clean and speckled fringe patterns and tested on
phase differences from a vibrating plate. Tang
et al.~\cite{tang2022coherent} fitted a network to a single noisy
optical phase map.

In LDH, the blood-flow signal is encoded in the temporal fluctuations
of the reconstructed complex field. Multi-look averaging combines
several views into one reconstruction, so pooling successive
holograms this way would discard the temporal sequence needed to
estimate the Doppler spectrum. Denoising successive optical phase
maps independently before rendering could also suppress genuine phase
fluctuations or introduce new ones. This could change which components
singular-value decomposition (SVD) rejects as clutter and alter the
Doppler spectrum computed by the short-time Fourier transform (STFT).
We therefore denoise the rendered videos.

For rendered LDH videos, conventional denoising methods filter the
observed frames directly. Spatial Gaussian filtering can suppress local fluctuations,
but it also blurs vessel boundaries and weak vascular structures.
Temporal averaging improves vascular visibility by combining
consecutive frames, but it mixes blood-flow states acquired at
different instants and may attenuate pulsation or smooth rapid
waveform features. Non-local methods such as BM3D and
V-BM4D~\cite{dabov2007bm3d,maggioni2012vbm4d} group similar spatial or
spatiotemporal blocks and filter them jointly in a transform domain.
Although powerful, these methods were primarily developed for
predefined noise models, whereas LDH fluctuations depend on the local
signal. Supervised neural networks such as DnCNN~\cite{zhang2017dncnn} can
learn more flexible restoration functions, but their training
normally requires clean targets, which are not available for real LDH
recordings.

Self-supervised denoising removes the requirement for clean training images. Noise2Noise (N2N)~\cite{lehtinen2018noise2noise} trains a network using two independently corrupted observations of the same underlying signal. When the target noise cannot be predicted from the input, minimizing a squared-error loss favours the signal shared by the two observations. When repeated observations are unavailable, Neighbor2Neighbor~\cite{neighbor2neighbor} constructs training pairs from neighbouring pixels of a single noisy image. Blind-spot methods instead hide selected pixels and predict them from their spatial surroundings~\cite{krull2019noise2void,batson2019noise2self,laine2019highquality,blind2unblind}. StructN2V~\cite{broaddus2020removing} extends this logic for structured noise, by also masking
neighbouring pixels whose noise is correlated with that of the target pixel during training.
Video methods such as UDVD~\cite{sheth2021udvd} and
STBN~\cite{chen2025stbn} also exploit temporal information
from neighbouring frames. DeepInterpolation ~\cite{lecoq2021deepinterpolation} and SUPPORT ~\cite{eom2023support} similarly use spatiotemporal context to reconstruct measurements without clean targets.

Despite these advances, existing approaches do not directly address the combination of spatial and temporal properties encountered in LDH. Pixelwise masking and neighbouring-pixel subsampling may retain part of the spatially correlated fluctuations. On the other hand, video denoisers and temporal filters can exploit adjacent frames, but the
underlying vascular state changes continuously throughout the cardiac cycle. These changes are not spatially uniform: retinal arteries, veins, and choroidal vessels may exhibit different amplitudes and opposite phases. Methods designed primarily to preserve spatial structures may therefore attenuate physiological dynamics, while methods that remain too close to the observed frame may leave substantial noise.

Cardiac quasi-periodicity nevertheless provides useful prior information. Frames acquired at the same fractional cardiac phase in different cardiac cycles generally represent more similar vascular states than arbitrary or adjacent frames, while containing different fluctuation realizations. They therefore form natural candidates for noisy-pair supervision. However, pairing complete phase-matched frames would treat them as noisy observations of the same underlying signal, and squared-error optimization would lead to a loss of differences that are specific to an individual cycle. In this sense, phase-matched full-frame training may improve vascular visibility at the cost of removing meaningful physiological variation.

To retain information from the current cycle, we propose
Phase2Patch, a self-supervised strategy based on phase-matched donor patches. During training, selected
patches of the target frame are replaced by co-located donor patches
sampled from phase-matched frames in other cardiac cycles, with a
donor sampled independently for each target patch. The
original target frame provides supervision only within the replaced patches.
Donor patches convey information about vascular location, morphology,
and the approximate blood-flow state at the corresponding cardiac
phase, while the surrounding unmodified pixels retain the spatial
context specific to the target frame. Patch replacement is used only to construct
self-supervised training examples; at inference, the trained network
is applied directly to complete, unmodified frames.

Evaluating this reconstruction requires considering noise suppression
and signal preservation together. We therefore develop an evaluation
framework with two complementary parts. First, controlled synthetic
sequences provide a known reference for measuring spatial restoration
and vascular-signal fidelity. They also allow reference-free metrics
to be compared with their ground-truth counterparts. Second, the
validated reference-free measures are applied to real LDH recordings,
where clean targets are unavailable. The framework evaluates image
restoration, preservation of the average cardiac waveform, retention
of beat-to-beat variation, and local behaviour in vessel segments.

The main contributions of this work are summarized as follows:
\begin{itemize}
\item We propose Phase2Patch for LDH denoising. The method combines vascular information from other cardiac cycles with the spatial context of the target frame and
does not require clean training targets.

\item We introduce and validate an evaluation framework that jointly assesses spatiotemporal denoising quality and cardiac waveform preservation using hand-crafted synthetic sequences and real LDH recordings.

\item We compare representative conventional, single-image, and
video-denoising approaches, and study the influence of frame
pairing, donor selection, and patch construction through ablation
experiments.
\end{itemize}

\section{Preliminaries}
\label{sec:preliminaries}

\subsection{Laser Doppler holography and cardiac dynamics}
\label{sec:ldh_preliminaries}

The data used throughout this paper are videos of the zeroth moment
($M_0$) of the Doppler power spectral density obtained through Holographic rendering and spatiotemporal filtering, enabling visualization of the retinal and choroidal vasculature and hemodynamics. See Section~\ref{sec:ldh_data} for more details. $M_0$ frames have been spatially registered after rendering, allowing co-located patches from different cardiac cycles to sample approximately the same fundus region.

Vascular signals are quasi-periodic. Successive cardiac cycles share a reproducible waveform, and individual beats can differ in amplitude or
shape. The videos also contain spatially correlated speckle, so fluctuations can extend over several neighbouring pixels. Denoising
should therefore preserve both the common cardiac waveform and meaningful beat-to-beat differences.

\subsection{Learning from noisy observations}
\label{sec:noisy_observations}

Noise2Noise~\cite{lehtinen2018noise2noise} trains a network using two
independently corrupted observations of the same underlying signal.
One noisy observation, $y_1$, serves as the input and the other, $y_2$,
as the target. With squared error, the training objective is
\begin{equation}
\min_{\theta}\ \mathbb{E}_{(y_1,y_2)}
\!\left[\lVert f_\theta(y_1)-y_2 \rVert_2^2\right].
\label{eq:noise2noise}
\end{equation}
When the target noise averages out given the input, minimizing a
squared-error loss favours the underlying signal.

Blind-spot methods such as Noise2Void~\cite{krull2019noise2void} hide
selected pixels in the input and use their original noisy values as
targets. The network predicts those values from the surrounding
pixels. With spatially correlated speckle, neighbouring pixels can
still carry information about the noise at a hidden location, making
it possible to reproduce part of that noise.

\section{Method}
\label{sec:method}

\subsection{Phase2Patch overview}
\label{sec:optimal}

Phase2Patch exploits the quasi-periodicity of cardiac signals to construct
training examples from a single noisy recording. Frames acquired at the
same fractional cardiac phase in different cycles generally represent
similar vascular states and can contain different noise realizations.
They therefore provide approximate noisy pairs. But when beat-specific
changes in a paired target frame are hard to predict from the input
frame, full-frame pairing can favour the waveform shared across cycles
and attenuate those changes (see Section~\ref{sec:abl_n2n}).

To retain information from the current beat, Phase2Patch combines
phase-matched pairing with the masking principle described in
Section~\ref{sec:noisy_observations}. For each target frame, we replace
selected patches in a copy of the frame with co-located patches from phase-matched frames in other cycles. The donor patches
provide information about local vascular structure and phase-dependent
intensity, while the pixels retained from the target frame provide
context about the current beat. The original noisy frame supplies the
training target at the replaced locations.

For example, an artery can appear in the same location at the same
phase of two beats but be brighter in one. The donor patch shows where
the artery is and gives an indication of its intensity at that phase.
If surrounding regions also show a stronger pulse in the current beat,
their intensities can help the network recover that difference inside
the replaced patch. A change confined to the replaced patch may be
harder to recover.

\begin{figure*}
    \centering
    \includegraphics[width=\linewidth]{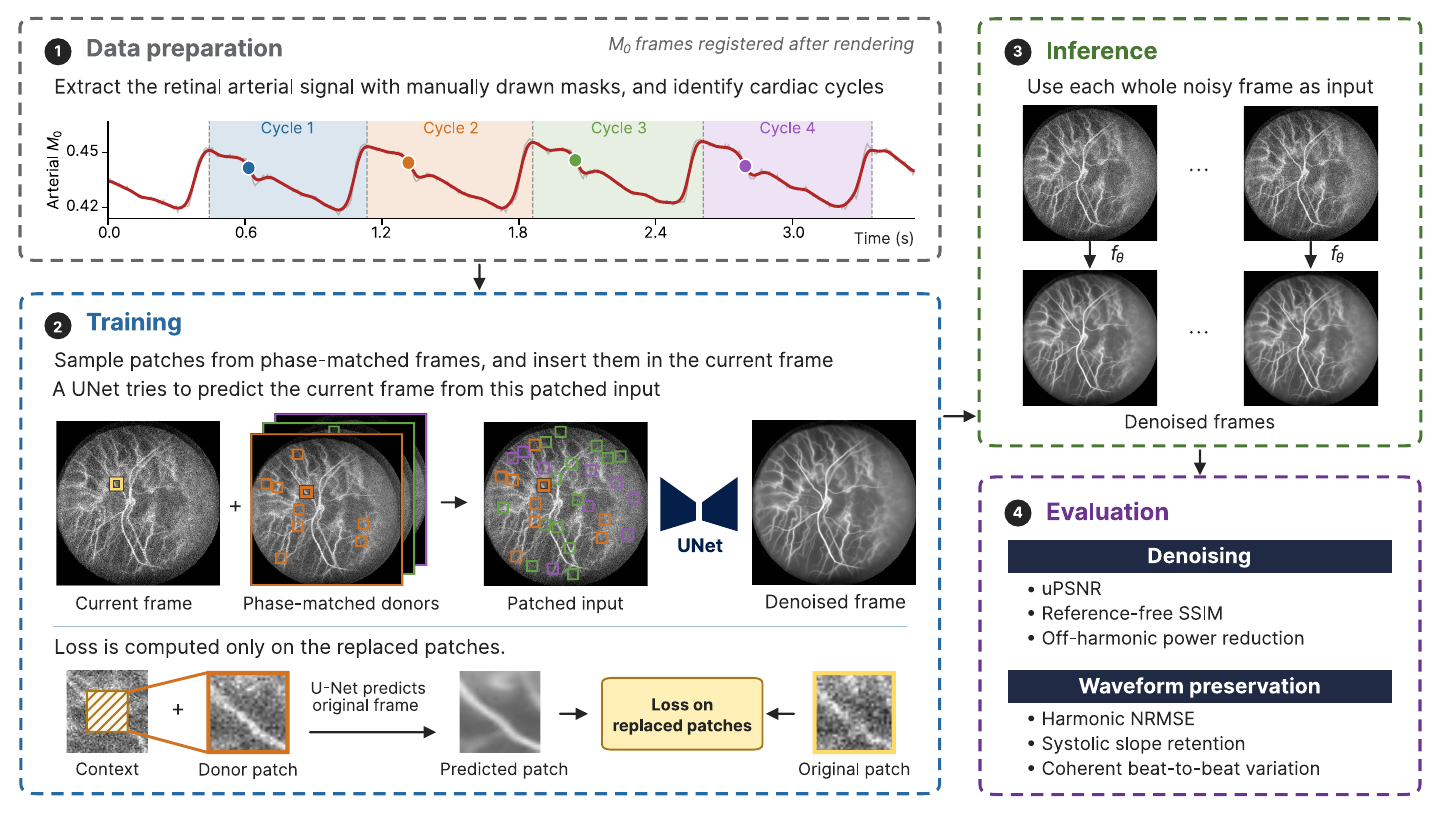}
    \caption{Phase2Patch for self-supervised LDH denoising. (1) Cardiac phase estimation from the retinal arterial signal. (2) Training with phase-matched donor patches and a loss restricted to the replaced locations. (3) Frame-by-frame inference on unmodified inputs. (4) Evaluation of denoising and cardiac waveform preservation using reference-free metrics.}
    \label{fig:method}
\end{figure*}

\subsection{Cardiac phase estimation and donor selection}
\label{sec:phase}

Finding phase-matched frames requires the cardiac phase of each frame. In each
video, a retinal artery is manually segmented following the procedure in
\cite{DopplerSegmentation}, and its mean intensity in each frame gives an
arterial intensity curve (Fig.~\ref{fig:method}, step~1). Short artifacts in
this curve, such as sudden drops or spikes, are
first flagged and repaired by interpolation. The cardiac period is estimated from the
normalized autocorrelation of the curve; candidate systolic peaks are then detected, and we keep the peak sequence
whose intervals are most consistent with this period. Two consecutive peaks delimit a cardiac cycle.

Since the cycles have different durations, the phase is defined as the
normalized position within the cycle. For a frame $t$ in the cycle
delimited by the peaks $a$ and $b$, with $a\leq t<b$, we define
\begin{equation}
\varphi_t = \frac{t - a}{b - a} \in [0, 1).
\label{eq:phase}
\end{equation}
In every other complete cycle, delimited by $a'$ and $b'$, the phase-matched
position is $a' + \varphi_t\,(b' - a')$; when it falls between two frames,
the two frames are linearly interpolated. Frames after the last peak, which
do not belong to a complete cycle, and frames flagged as artifacts are not
used for pairing.

\subsection{Training pairs and masked loss}
\label{sec:donor_patches}

To denoise $M_0$ videos, we train the network on a large number of patches,
as shown in Fig.~\ref{fig:method} (step~2). For each training sample, we
randomly select one target frame $y$ and 128 non-overlapping $16\times16$
patches within the imaging diaphragm. We replace each patch with a
co-located, phase-matched donor patch from another cycle. A donor is
sampled independently for each patch, and its intensities are used
without rescaling.

Given this patch-replaced input $x$, the network $f_\theta$ predicts the
original values at the replaced locations using the surrounding region
and the phase-matched donor patches. The loss is the mean squared error
over the masked region. Therefore, our training objective is a masked version of eq.~\ref{eq:noise2noise}: 
\begin{equation}
\min_{\theta}\ \mathbb{E}\!\left[
\frac{\sum_p M_p \bigl(f_\theta(x)_p-y_p\bigr)^2}{\sum_p M_p}
\right],
\label{eq:masked_loss}
\end{equation}
where $p$ indexes pixels, the binary mask $M$ equals 1 inside the replaced
patches and 0 elsewhere and the expectation is taken over training samples.

At a replaced pixel $p$, we can write the noisy target as
\begin{equation}
y_p=s_p+\epsilon_p+n_p
\end{equation}
where $s_p$ is the periodic signal,
$\epsilon_p$ is the beat-specific variation, and $n_p$ is the noise.
If the target noise has approximately zero mean given the patch-replaced
input at the supervised locations, this predictor approximates the conditional mean of the underlying signal~\cite{lehtinen2018noise2noise} ; in our case, the conditional mean of the periodic signal and beat-specific variation:

\begin{equation}
\begin{aligned}
f_p^*(x)
&= \mathbb{E}[s_p+\epsilon_p\mid x,M_p=1] \\
&= \mathbb{E}[s_p\mid x,M_p=1]  + \mathbb{E}[\epsilon_p\mid x,M_p=1].
\end{aligned}
\label{eq:optimal_components}
\end{equation}

To correctly recover the underlying signal, the noisy input must therefore contain both the periodic signal and the variation of the current frame ; the former is provided by the phase-matched replacement patches, the latter by the target frame context (Fig.~\ref{fig:method} step~2).

Replacing the target pixels hides their observed noise, but nearby
intact pixels can still reveal part of the speckle at the patch edge.
If $\ell$ is the spatial correlation length of
the noise and $P$ is the patch side length, a boundary strip of width
$\ell$ occupies about $4\ell/P$ of the patch when $\ell$ is small
relative to $P$. Increasing the patch size reduces this fraction, but
also puts more pixels farther from intact local context. We use
$16\times16$ patches based on the trade-off observed in the patch-size
ablation (Section~\ref{sec:abl_block}).

\subsection{Network and frame-by-frame inference}
\label{sec:inference}

The denoising network is a single-frame U-Net~\cite{ronneberger2015unet}
with five downsampling levels (32, 64, 128, 256 and 512 channels) and
a 512-channel bottleneck at $16\times10$ pixels. Each convolutional
block contains two $3\times3$ convolutions, each followed by group
normalization~\cite{wu2018groupnorm} (8 groups) and SiLU
activation~\cite{elfwing2018silu}. Downsampling uses strided
$3\times3$ convolutions, and upsampling uses $2\times2$ transposed
convolutions with skip connections. The final convolution predicts the restored frame.

At inference, each complete noisy input frame is fed to the network
independently, without cardiac phase information or a donor frame
(Fig.~\ref{fig:method}, step~3). As in Noise2Void~\cite{krull2019noise2void},
patch replacement is used only during training.

\section{Experimental Protocol}
\label{sec:evaluation}

Evaluating denoising without a clean reference is not
straightforward. A common approach uses full-reference metrics such as PSNR and SSIM on synthetic data, requiring a known clean reference and a noise model representative of the application. ~\cite{marcos2022evaluating} introduces uMSE and uPSNR, proved to be asymptotically consistent estimators of the supervised MSE and PSNR which do not require a clean reference but rely on independent noisy observations of the same underlying signal. Some works (\cite{li2026mask2restore, vaheb2026astrosure}) with no access to clean-reference combine these approaches, by generating synthetic references alongside a representative noise model, allowing to show the correspondence of full-reference metrics and reference-free metrics, which strengthens the confidence in the reference-free metrics. Application-oriented evaluation instead examines consistency with the acquisition, analyzes the removed residual, or measures performance on a downstream task such as segmentation or biomarker estimation. These approaches are complementary: better image fidelity or visual appearance does not necessarily imply better preservation of the information needed for the application. 

This distinction is particularly important for our $M_0$ videos. Improving vessel visibility is desirable, but denoising may also attenuate blood-flow variations within vessels. Moreover, vascular dynamics differ among arteries, veins, and choroidal regions, while small or low-contrast vessels may be especially vulnerable to smoothing. Evaluation must therefore consider noise suppression and temporal dynamics together.

In summary, to evaluate and compare different denoising methods, we : establish reference-free metrics for spatiotemporal denoising and vascular signal preservation, with corresponding ground-truth metrics ; assess their correspondence using a synthetic reference with known noise ; evaluate real $M_0$ videos, by considering the trade-off between denoising and preservation of the cardiovascular temporal dynamics.

\subsection{Dataset}
\label{sec:ldh_data}

We use power Doppler videos reconstructed from interferometric
recordings with the open-source Python software \textit{HoloDoppler}. The raw data consist of 8-bit,
$512\times320$-pixel Mach--Zehnder inline interferograms acquired at $37{,}037$ frames/s
with \textit{Holovibes}~\cite{dubosc2025holovibes}. The current device setup is depicted in \cite{fischer2024retinal}, while \cite{bratasz2022diffuse} explains the experimental protocol.

Holograms are reconstructed in the retinal plane by Fresnel propagation, followed by singular-value decomposition for clutter rejection.
High-pass filtering of the temporal frequency spectrum obtained by the short-time Fourier transform (256-frame windows) suppresses the low-frequency components from static tissue and eye motion and retains frequency shifts associated with moving red blood cells~\cite{puyo2018ldh}. The zeroth spectral moment, $M_0$, is obtained by integrating the Doppler power spectral
density between 6 and 18.3~kHz after reconstruction and clutter
filtering~\cite{puyo_spatial,puyo2018ldh}. $M_0$ videos are also called power Doppler videos. Flat-field correction and rigid in-plane registration is applied to the rendered $M_0$ frames after Doppler rendering. The main evaluation uses seven recordings of either 512 or 640 rendered frames, with typically 4--6 cardiac cycles per recording. The complete acquisition and reconstruction pipeline is described in \cite{DopplerSegmentation}, and its settings are provided with the dataset. Training, inference, and quantitative evaluation used the native $512\times320$-pixel frames. For display, the full-frame $M_0$ images shown in the figures were spatially interpolated to square dimensions.

The public dataset~\cite{dubosc2026phase2patchdata} contains 14 pseudonymized laser Doppler holography $M_0$ videos, comprising seven retinal-focused recordings, i.e. centered on the optic-disc, and seven choroidal-focused recordings. Only the retinal-focused dataset is used for quantitative evaluation ; we needed measures with at least 4 complete cardiac cycles and a diversity of patients and measures sufficient to avoid redundancy, and choroid-focused measures did not satisfy these requirements.

Before training, a ROI is defined by masking the pixels outside the circular imaging diaphragm. Each recording is divided by its maximum intensity over all frames and all pixels inside the ROI. This single normalization
factor is used throughout the recording and retained to restore the
output intensity scale.

Vascular signals are evaluated using manually annotated retinal
artery and vein masks, following the procedure described in ~\cite{DopplerSegmentation}. Choroidal vessels are segmented using
a Frangi vesselness-based pipeline. These regions are analyzed
separately, with overlaps excluded from the evaluation masks.
The background mask covers the imaging diaphragm after excluding
vessel masks and a margin around them. The selected signal-preservation
metrics reported below focus on retinal arteries and veins, for which fixed
vessel segments are available; choroidal measurements remain exploratory.

\subsection{Synthetic Reference Construction}
\label{subsec:synthetic_noise}

Since no reference is available, we build synthetic reference videos directly from our training recordings. Our idea is the following: the noise can be fully minimized by averaging the whole sequence. But the resulting average $M_0$ image loses temporal fluctuations, including vascular signals ; therefore, we extract the retinal and choroidal signals, approximate their clean reference by removing high frequency temporal fluctuations, and re-inject them within the masks.

Here are the implementation details: for each retinal-arterial, retinal-venous, and choroidal region,
we extract the mean-intensity trace and suppress high-frequency
fluctuations using a fourth-order Butterworth low-pass filter with a 10~Hz cutoff, applied forward and backward to avoid phase shifts.
This retains low-frequency differences between individual cardiac cycles. We remove the fitted linear trend,
normalize each trace by its mean, and add a common linear intensity trend of 10\% from the start to the end of the sequence to add variability.

Regional masks $m_R(p)$ are blurred with a Gaussian kernel
($\sigma=1$ pixel) to soften their boundaries. The filtered regional
signals modulate vessel contrast above an estimated local background,
rather than the entire image intensity. Overlapping regional contributions are
added, with a local background floor applied afterward to prevent negative values.

The benchmark applies spatially correlated multiplicative speckle:
\begin{equation}
\widetilde X(t,p)=
X(t,p)G(t,p),
\end{equation}
where $X$ is the synthetic reference and $G$ is the average of 80
independent speckle intensity fields. Each field is generated by smoothing
the real and imaginary parts of complex Gaussian noise with a spatial
Gaussian kernel ($\sigma=0.65$ pixels), taking the squared magnitude, and
normalizing its mean within the imaging diaphragm to one. New fields are
drawn independently for each frame.

\subsection{Training}
\label{sec:training}

We train a separate Phase2Patch model from randomly initialized weights
for each recording. We shuffle the eligible target frames and visit each
once per pass, drawing fresh phase-matched donor patches for each
presentation. The squared reconstruction error is averaged over the
replaced pixels in each sample and then across the batch.

We use AdamW with a learning rate of $5\times10^{-5}$, a weight decay
of 0.01, gradient-norm clipping at 1.0, and a batch size of 2. All
eligible target frames and donor cycles from the recording are available
for training. Each run stops after exactly 8,000 optimizer updates. The fixed training budget is a common practice \cite{lehtinen2018noise2noise, neighbor2neighbor, blind2unblind, broaddus2020removing, chen2025stbn}, as models are trained on the specific image they aim to denoise, so no validation data is available for suitable stopping criteria. For short LDH recordings, we could hold out frames and use a validation loss or the evaluation metrics ; but it would either require to hold out a whole cycle for the evaluation data to be representative, thereby leaving less data for training, or select only few frames and propose a biased evaluation. A fixed endpoint gives every run a reproducible stopping rule and avoids choosing each method’s checkpoint using the scores later reported in the benchmark. 
All reported results for learned methods use only the checkpoint at that
fixed update, including on real and synthetic recordings and in the
Phase2Patch ablations. The evaluation therefore measures the quality of
self-supervised denoising when the model is fitted to the recording
being denoised.

\subsection{Evaluation metrics}
\label{sec:metrics}

We separate the evaluation into two complementary dimensions: spatiotemporal
denoising quality and preservation of vascular temporal dynamics. Each
dimension contains metrics that use the synthetic reference and corresponding
reference-free (RF) metrics that can also be applied to real recordings.

The synthetic experiment serves two purposes. It measures reconstruction
against a known reference and tests whether the RF metrics lead to conclusions
similar to their ground-truth (GT) counterparts.

All metrics are first computed for each recording. Vascular metrics are computed separately for retinal arteries and veins and then averaged within
each recording. The whole artery/vein masks are used ; while the noise is greater for small segments due to less spatial averaging, the computed metrics are less stable, and designing GT/RF metrics with good correspondence is harder. Beat-to-beat variation additionally uses the prepared vessel segments. 

\subsubsection{Spatiotemporal denoising quality}
\label{subsubsec:overall_spatial_comparison}

To evaluate the overall denoising quality with no reference signal or known noise, we measure global restoration error, spatial structural
agreement and temporal noise suppression.

\paragraph{Phase-matched uPSNR.}
For synthetic videos, ground-truth PSNR uses the MSE between the
denoised and clean videos. For evaluation without a clean reference,
we adapt the uPSNR estimator of \citet{marcos2022evaluating}.

Phase-matched uPSNR compares the denoised frame with
noisy observations and uses the differences between those
observations to estimate a noise correction. Although neighboring frames are usually very similar, they still carry small
differences - especially during the systolic upstroke, when
arterial intensity rises rapidly. For both synthetic and real
videos, we therefore select observations at the same fractional cardiac
phase in the other complete cardiac cycles, using linear
interpolation between noisy frames when needed. This requires at least four complete cycles.

For each eligible denoised frame $D_t$, we compute its mean MSE against
the $K_t$ phase-matched references $R_i$. The noise correction is half
the mean MSE across distinct pairs of references. Each MSE is computed
over the scored pixels.
\begin{equation}
\begin{aligned}
\mathrm{MSE}_{\mathrm{avg}}(t)
&= \frac{1}{K_t}\sum_i \mathrm{MSE}(D_t,R_i),\\
\mathrm{MSE}_{\mathrm{corr}}(t)
&= \frac{2}{K_t(K_t-1)}
   \sum_{i<j}\mathrm{MSE}(R_i,R_j).
\end{aligned}
\end{equation}
We subtract the correction the mean error of
the denoised frame
\begin{equation}
    \mathrm{uMSE}_t=\mathrm{MSE}_{\mathrm{avg}}(t)
-\frac{1}{2}\mathrm{MSE}_{\mathrm{corr}}(t),
\end{equation}
and average over the $n$ eligible frames
\begin{equation}
\mathrm{uMSE}=\frac{1}{n}\sum_{t=1}^{n}\mathrm{uMSE}_t,
\qquad
\mathrm{uPSNR}=10\log_{10}\!\left(\frac{1}{\mathrm{uMSE}}\right).
\end{equation}
The correction estimates noise power when the references are
independent noisy observations of the same signal. Because
phase-matched frames can differ physiologically across cycles,
we interpret uPSNR as a surrogate for ground-truth PSNR.

\paragraph{Reference-free SSIM.}
The Structural Similarity Index (SSIM) is a widespread metric that evaluates image denoising by comparing local luminance, contrast, and structure between a denoised image and a clean reference. For synthetic videos, GT SSIM is computed between each denoised frame and its corresponding clean frame, then averaged. For RF
SSIM, the temporal mean of the noisy video provides a structural reference
for the same sampled frames. This reference represents average vessel
structure and contrast across the cardiac cycle. For both GT and RF, the
SSIM map is averaged only over the ROI.

Let $D_t$ denote a denoised frame, $\overline{Y}$ the temporal mean of the
observed sequence, and $n$ the number of frames.
Reference-free SSIM is
\begin{equation}
\mathrm{SSIM}^{\mathrm{RF}}
=
\frac{1}{n}\sum_{t=1}^n
\mathrm{SSIM}(D_t,\overline{Y}).
\end{equation}

\paragraph{Full-video off-harmonic power reduction.}
Although the noise is unknown, we know it introduces unwanted temporal fluctuations that denoising should reduce. But simply measuring the reduction of all fluctuations would also reward suppression of the cardiac pulsation; we therefore exclude the cardiac-harmonic bands and use the reduction in the remaining, off-harmonic power as an approximation of denoising strength.
Temporal spectra are computed independently at every pixel after linear
detrending and Hann windowing. The cardiac fundamental $f_0$ is the inverse
of the median interval between cardiac peaks. Power is summed over the full
stored frame after excluding bands with a half-width of one Fourier bin
around the first ten cardiac harmonics. The DC component and frequencies
below $f_0/2$ are also excluded. If
$P_{\mathrm{off}}(Z)$ denotes the remaining power, the RF reduction is
\begin{equation}
R_{\mathrm{off}}^{\mathrm{RF}}=
10\log_{10}\!\left(
\frac{P_{\mathrm{off}}(Y)}{P_{\mathrm{off}}(D)}
\right).
\end{equation}
For synthetic data, $R_{\mathrm{off}}^{\mathrm{GT}}$ applies the same
calculation to the noisy and denoised residuals, $Y-X$ and $D-X$.
Excluding ten harmonics limits the risk of counting rapid physiological
pulsation as noise. Off-harmonic power can still include physiological
fluctuations outside those bands.

\subsubsection{Preservation of Vascular Temporal Dynamics}
\label{signal_preservation}

To estimate how well the underlying clean vascular signals are preserved, we leverage three strategies: approximate the clean signal by filtering in only the first dominant harmonics ; measure quantities that should vary negligibly between clean and noisy data ; and remove the uncorrelated contribution of noise through coherence. Following these strategies, we measure waveform fidelity with the approximated clean signal, systolic slope retention error and coherent beat-to-beat variation error. These metrics are complementary, and were chosen to detect different perturbations, as a method can preserve the average pulse while smoothing rapid transitions or suppressing differences between successive cycles.

In the following sections, $x(t)$, $y(t)$, and $d(t)$ denote vascular traces from the clean
synthetic reference, noisy input, and denoised output, respectively.

\paragraph{Waveform NRMSE.}
For ground-truth waveform NRMSE, the straightforward way to estimate how well
the underlying reference signal is preserved is to compute its distance from
the denoised signal. We use the RMSE normalized by the peak-to-peak range of
$x$:
\begin{equation}
\mathrm{NRMSE}^{\mathrm{GT}} =
\frac{\operatorname{RMSE}(d,x)}
{\max(x)-\min(x)}.
\end{equation}
When no reference signal is available, we approximate it by retaining only
the harmonics of the original noisy signal. For harmonic-target NRMSE, we construct a target
$\widehat y_H$ independently for every complete cardiac cycle by retaining
its DC component and first ten harmonics. The reconstructed cycles are
pooled and compared with the corresponding unfiltered denoised samples:
\begin{equation}
\mathrm{NRMSE}^{\mathrm{RF}} =
\frac{\operatorname{RMSE}(d,\widehat y_H)}
{\max(\widehat y_H)-\min(\widehat y_H)}.
\end{equation}
The cycle-wise construction retains observed differences between beats, but
remains an approximate reference because it can retain harmonic noise and
remove genuine components outside the selected harmonics.

\paragraph{Systolic slope retention error.}
A method can preserve the overall waveform while smoothing its steepest systolic transitions. We therefore measure how well it retains the slopes of the arterial upstroke and the corresponding venous decline. We focus on the systolic slope because it is the easiest quasi-periodic event to characterize, and it represents a simple to interpret deformation that carries rich information, as the systolic upstroke is an important cardiac characteristic \cite{puyo2019waveform, wood2026novelupstroke, takizawa2021retinalupstroke, enomoto2021characterizationupstroke}.

Around each arterial upstroke found during the cardiac cycles segmentation pipeline, we use the noisy trace filtered at 20~Hz to locate the
strongest derivative extremum of the expected sign within 10\% of the local
cardiac period. We fit a straight line to each unfiltered trace within the
same window, with a half-width of 6\% of the local period and a minimum of
two frames on either side of the extremum. Let $s_{d,j}$ and $s_{r,j}$ be the denoised and reference slopes at eligible transition $j$. The systolic slope retention error for one vessel class is
\begin{equation}
E_{\mathrm{SSR}} =
\frac{1}{N}\sum_{j=1}^{N}
\left|\frac{s_{d,j}}{s_{r,j}}-1\right|.
\end{equation}
Only transitions with no flagged outliers and reference slopes of the expected sign are included. The GT error $E_{\mathrm{SSR}}^{\mathrm{GT}}$ uses slopes
from $x$, whereas the RF error $E_{\mathrm{SSR}}^{\mathrm{RF}}$ uses slopes
from $y$.
A value of zero indicates exact slope retention. An average error of 0.2 indicates that systolic slopes were flattened and/or steepened of 20\% in average.

\paragraph{Coherent beat-to-beat variation error.}
A denoising method may preserve the average cardiac waveform while replacing
individual beats with an average cycle. Waveform NRMSE and systolic slope retention error alone
may therefore overlook the loss of genuine beat-to-beat variation. Directly
measuring beat-to-beat differences is also difficult because these differences
contain both physiological variation and noise. We focus on the component
that varies coherently across spatially distinct vessel segments, where
shared physiological variation can be detected.

Vessel segments of each class are divided into two interleaved spatial
groups, denoted $A$ and $B$. Each segment trace is normalized by its temporal
mean before averaging within its group. Complete cardiac cycles are
resampled to a common phase grid, and each group's mean cycle is subtracted
to isolate beat-to-beat residuals. Let $D_A$
and $D_B$ be the residuals obtained from the denoised sequence, and let $R_A$
and $R_B$ be reference residuals. The coherent variation gain is estimated by
cross-fitting the two groups:
\begin{equation}
G_{\mathrm{BTV}} =
\frac{
    \langle D_A,R_B\rangle+
    \langle D_B,R_A\rangle
}{
    2\langle R_A,R_B\rangle
},
\end{equation}
where the inner products are averaged over cardiac cycles and phase. By
comparing each denoised group with the opposite reference group, this
construction reduces the contribution of spatially uncorrelated noise while
retaining beat-to-beat differences shared across vessels.

For the GT metric, $R_A$ and $R_B$ are obtained from the clean synthetic
reference. For the RF metric, they are obtained from the corresponding groups
in the noisy input. The two metrics therefore use the same estimator and
differ only in the available reference. In both cases, the gain is converted
into the bounded signed-gain error
\begin{equation}
E_{\mathrm{BTV}} =
\frac{|G_{\mathrm{BTV}}-1|}
     {|G_{\mathrm{BTV}}|+1}.
\end{equation}
The resulting metrics are denoted $E_{\mathrm{BTV}}^{\mathrm{GT}}$ and
$E_{\mathrm{BTV}}^{\mathrm{RF}}$. The error is zero for unit coherent gain,
treats reciprocal attenuation and amplification equally, and equals one when
the coherent variation is suppressed or reversed in sign. It requires at
least four prepared vessel segments, two complete cardiac cycles, and a
positive mean product between the two groups' reference residuals.

\section{Results}
\label{sec:results}

\begin{figure*}[t]
    \centering
    \begin{subfigure}[t]{0.485\textwidth}
        \centering
        \includegraphics[width=\linewidth]{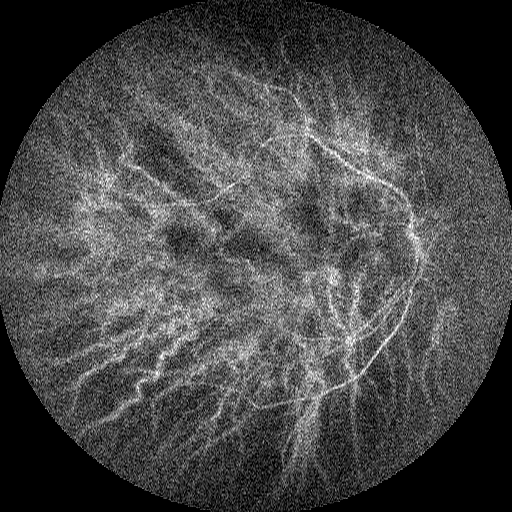}
        \caption{Noisy input}
        \label{fig:choroid-noisy}
    \end{subfigure}\hfill
    \begin{subfigure}[t]{0.485\textwidth}
        \centering
        \includegraphics[width=\linewidth]{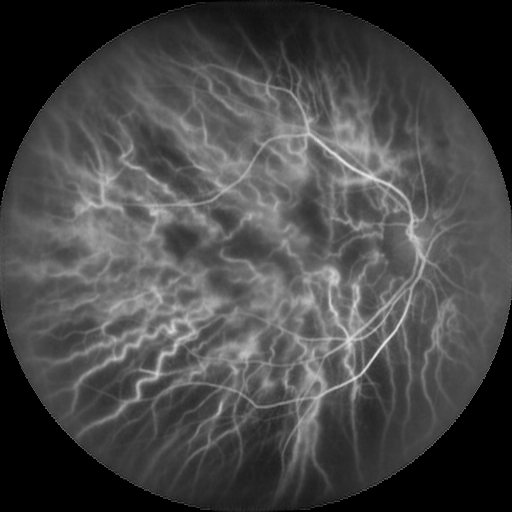}
        \caption{Phase2Patch}
        \label{fig:choroid-phase2patch}
    \end{subfigure}
    \caption{Choroid-focused $M_0$ systolic frame before and after Phase2Patch denoising.}
    \label{fig:choroid}
\end{figure*}

Quantitative evaluation is conducted on the 7-measures retinal-focused dataset described in \ref{sec:ldh_data}. Although choroidal-focused measures are not used for reasons explained in \ref{sec:ldh_data}, we still show an illustration of a denoised choroid-focused measure in Fig. \ref{fig:choroid}.

We compare Phase2Patch with the noisy input, temporal averaging, BM3D,
Noise2Noise, Neighbor2Neighbor, Blind2Unblind, StructN2V, UDVD, and STBN.
Noise2Noise is evaluated on synthetic data, where independent noisy views
of the same clean frame can be generated. BM3D uses a CUDA open source implementation \cite{mellbin_vapoursynth}. A standard-deviation of $\sigma$ = 0.08 on normalized intensities was chosen empirically. For all other methods, the original implementation was used, and trained individually on each method with the same 8000-updates fixed budget.

\begin{table*}[t]
\centering
\caption{Spatiotemporal denoising quality (mean $\pm$ sample standard deviation across seven recordings). Phase2Patch uses $16\times16$ patches. GT metrics use the synthetic clean videos. RF metrics use only the noisy input as a reference. Among denoising methods, the best and second-best available values are shown in bold and underlined, respectively.}
\label{tab:spatiotemporal_quality}
\begingroup
\fontsize{8}{9}\selectfont
\setlength{\tabcolsep}{2.0pt}
\renewcommand{\arraystretch}{1}
\setlength{\aboverulesep}{0.40ex}
\setlength{\belowrulesep}{0.40ex}
\newcommand{\res}[2]{\ensuremath{#1{\scriptstyle\,\pm #2}}}
\newcommand{\bestres}[2]{\ensuremath{\mathbf{#1}{\scriptstyle\,\mathbf{\pm #2}}}}
\newcommand{\secondres}[2]{\ensuremath{\underline{#1{\scriptstyle\,\pm #2}}}}
\begin{adjustbox}{max width=\textwidth,center}
\begin{tabular}{@{}llccccccccc@{}}
\toprule
Category & Method &
\multicolumn{3}{c}{Synthetic speckle (GT)} &
\multicolumn{3}{c}{Synthetic speckle (RF)} &
\multicolumn{3}{c}{\textbf{Real $M_0$ (RF)}} \\
\cmidrule(lr){3-5}\cmidrule(lr){6-8}\cmidrule(lr){9-11}
& & $\mathrm{PSNR}$ $\uparrow$
& $\mathrm{SSIM}$ $\uparrow$
& $R_{\mathrm{off}}^{\mathrm{GT}}$ $\uparrow$
& $\mathrm{uPSNR}$ $\uparrow$
& $\mathrm{SSIM}^{\mathrm{RF}}$ $\uparrow$
& $R_{\mathrm{off}}^{\mathrm{RF}}$ $\uparrow$
& $\mathbf{uPSNR}$ $\uparrow$
& $\mathbf{SSIM^{RF}}$ $\uparrow$
& $\mathbf{R_{off}^{RF}}$ $\uparrow$ \\
\midrule
Baseline & Noisy input
& \res{28.24}{1.04} & \res{0.413}{0.050} & \res{0.00}{0.00}
& \res{28.16}{1.05} & \res{0.412}{0.050} & \res{0.00}{0.00}
& \res{29.17}{2.63} & \res{0.456}{0.143} & \res{0.00}{0.00} \\
\midrule
\multirow{2}{*}{Non-learning}
& 11-frame average
& \res{38.65}{1.05} & \res{0.872}{0.025} & \res{12.91}{0.18}
& \res{37.91}{1.14} & \res{0.870}{0.025} & \res{12.77}{0.18}
& \res{38.63}{2.17} & \res{0.877}{0.043} & \res{12.01}{0.88} \\

& BM3D
& \res{38.32}{1.48} & \res{0.935}{0.023} & \res{11.31}{0.85}
& \res{37.67}{1.53} & \res{0.927}{0.025} & \res{11.21}{0.84}
& \res{40.02}{1.10} & \secondres{0.961}{0.007} & \res{13.66}{2.14} \\

\midrule
Noisy--Noisy
& Noise2Noise
& \secondres{39.81}{1.64} & \secondres{0.957}{0.011} & \res{14.99}{1.23}
& \secondres{38.95}{1.65} & \secondres{0.949}{0.012} & \res{14.76}{1.26}
& -- & -- & -- \\
\midrule
\multirow{3}{*}{Blind-spot}
& Neighbor2Neighbor
& \res{32.09}{1.11} & \res{0.639}{0.053} & \res{3.90}{0.14}
& \res{31.92}{1.12} & \res{0.637}{0.053} & \res{3.88}{0.14}
& \res{37.55}{1.60} & \res{0.885}{0.034} & \res{9.03}{3.35} \\

& Blind2Unblind
& \res{32.37}{1.06} & \res{0.658}{0.048} & \res{4.23}{0.12}
& \res{32.19}{1.08} & \res{0.655}{0.048} & \res{4.22}{0.12}
& \res{39.67}{1.55} & \res{0.936}{0.031} & \res{11.89}{4.16} \\

& StructN2V
& \res{36.27}{0.63} & \res{0.949}{0.010} & \secondres{15.84}{1.60}
& \res{35.95}{0.62} & \res{0.943}{0.012} & \secondres{15.66}{1.65}
& \res{37.10}{1.17} & \res{0.950}{0.010} & \res{15.78}{2.87} \\
\midrule
\multirow{2}{*}{Spatiotemporal}
& UDVD
& \res{35.78}{1.62} & \res{0.816}{0.056} & \res{8.73}{1.53}
& \res{35.41}{1.61} & \res{0.811}{0.056} & \res{8.69}{1.53}
& \res{40.31}{1.99} & \res{0.958}{0.009} & \secondres{15.93}{3.44} \\

& STBN
& \res{33.63}{1.15} & \res{0.718}{0.049} & \res{5.56}{0.27}
& \res{33.39}{1.19} & \res{0.713}{0.049} & \res{5.54}{0.28}
& \secondres{41.51}{1.66} & \res{0.954}{0.020} & \res{14.45}{4.32} \\
\midrule
Proposed
& \textbf{Phase2Patch}
& \bestres{46.17}{0.77} & \bestres{0.989}{0.003} & \bestres{23.42}{0.46}
& \bestres{42.78}{1.65} & \bestres{0.983}{0.005} & \bestres{22.02}{0.97}
& \bestres{45.51}{3.77} & \bestres{0.987}{0.004} & \bestres{19.49}{4.53} \\
\bottomrule
\end{tabular}
\end{adjustbox}
\endgroup
\end{table*}

\begin{table*}[t]
\centering
\caption{Cardiac-signal preservation (mean $\pm$ sample standard deviation across the seven recordings). Phase2Patch uses $16\times16$ patches. GT metrics use the synthetic clean videos. RF metrics use only the noisy input as a reference. Among denoising methods, the best and second-best available values are shown in bold and underlined, respectively.}
\label{tab:cardiac_signal_preservation}
\begingroup
\fontsize{8}{9}\selectfont
\setlength{\tabcolsep}{2.0pt}
\renewcommand{\arraystretch}{1}
\setlength{\aboverulesep}{0.40ex}
\setlength{\belowrulesep}{0.40ex}
\newcommand{\res}[2]{\ensuremath{#1{\scriptstyle\,\pm #2}}}
\newcommand{\bestres}[2]{\ensuremath{\mathbf{#1}{\scriptstyle\,\mathbf{\pm #2}}}}
\newcommand{\secondres}[2]{\ensuremath{\underline{#1{\scriptstyle\,\pm #2}}}}
\begin{adjustbox}{max width=\textwidth,center}
\begin{tabular}{@{}llccccccccc@{}}
\toprule
Category & Method &
\multicolumn{3}{c}{Synthetic speckle (GT)} &
\multicolumn{3}{c}{Synthetic speckle (RF)} &
\multicolumn{3}{c}{\textbf{Real $M_0$ (RF)}} \\
\cmidrule(lr){3-5}\cmidrule(lr){6-8}\cmidrule(lr){9-11}
& & $\mathrm{NRMSE}^{\mathrm{GT}}$ $\downarrow$ & $E_{\mathrm{SSR}}^{\mathrm{GT}}$ $\downarrow$ & $E_{\mathrm{BTV}}^{\mathrm{GT}}$ $\downarrow$ &
$\mathrm{NRMSE}^{\mathrm{RF}}$ $\downarrow$ & $E_{\mathrm{SSR}}^{\mathrm{RF}}$ $\downarrow$ & $E_{\mathrm{BTV}}^{\mathrm{RF}}$ $\downarrow$ &
$\mathbf{NRMSE^{RF}}$ $\downarrow$ & $\mathbf{E_{SSR}^{RF}}$ $\downarrow$ & $\mathbf{E_{BTV}^{RF}}$ $\downarrow$ \\
\midrule
Baseline & Noisy input
& \res{0.016}{0.002} & \res{0.022}{0.011} & \res{0.002}{0.001}
& \res{0.018}{0.002} & \res{0.000}{0.000} & \res{0.000}{0.000}
& \res{0.029}{0.008} & \res{0.000}{0.000} & \res{0.000}{0.000} \\
\midrule
\multirow{2}{*}{Non-learning}
& 11-frame average
& \bestres{0.017}{0.004} & \res{0.187}{0.029} & \bestres{0.003}{0.005}
& \bestres{0.020}{0.003} & \res{0.187}{0.037} & \bestres{0.003}{0.004}
& \bestres{0.037}{0.008} & \res{0.207}{0.048} & \res{0.171}{0.093} \\

& BM3D
& \res{0.061}{0.015} & \res{0.037}{0.020} & \secondres{0.010}{0.007}
& \res{0.063}{0.016} & \res{0.031}{0.020} & \secondres{0.009}{0.007}
& \res{0.103}{0.035} & \secondres{0.029}{0.019} & \secondres{0.038}{0.019} \\

\midrule
Noisy--Noisy
& Noise2Noise
& \res{0.101}{0.047} & \res{0.066}{0.033} & \res{0.024}{0.016}
& \res{0.104}{0.047} & \res{0.066}{0.032} & \res{0.024}{0.017}
& -- & -- & -- \\
\midrule
\multirow{3}{*}{Blind-spot}
& Neighbor2Neighbor
& \res{0.032}{0.011} & \secondres{0.032}{0.009} & \res{0.015}{0.011}
& \res{0.034}{0.011} & \bestres{0.025}{0.009} & \res{0.015}{0.011}
& \res{0.064}{0.028} & \res{0.035}{0.030} & \bestres{0.025}{0.013} \\

& Blind2Unblind
& \res{0.038}{0.018} & \res{0.038}{0.006} & \secondres{0.010}{0.004}
& \res{0.040}{0.018} & \res{0.033}{0.007} & \res{0.011}{0.003}
& \res{0.087}{0.047} & \res{0.034}{0.024} & \res{0.043}{0.029} \\

& StructN2V
& \res{0.138}{0.055} & \res{0.169}{0.138} & \res{0.086}{0.061}
& \res{0.142}{0.056} & \res{0.163}{0.143} & \res{0.086}{0.062}
& \res{0.137}{0.059} & \res{0.127}{0.082} & \res{0.063}{0.030} \\
\midrule
\multirow{2}{*}{Spatiotemporal}
& UDVD
& \res{0.059}{0.049} & \res{0.055}{0.024} & \secondres{0.010}{0.007}
& \res{0.062}{0.052} & \res{0.055}{0.030} & \res{0.011}{0.006}
& \res{0.178}{0.146} & \res{0.100}{0.031} & \res{0.085}{0.064} \\

& STBN
& \secondres{0.028}{0.010} & \bestres{0.030}{0.023} & \res{0.011}{0.011}
& \secondres{0.030}{0.010} & \secondres{0.026}{0.027} & \res{0.011}{0.011}
& \secondres{0.042}{0.021} & \bestres{0.027}{0.011} & \res{0.043}{0.025} \\
\midrule
Proposed
& \textbf{Phase2Patch}
& \res{0.063}{0.021} & \res{0.152}{0.051} & \res{0.085}{0.046}
& \res{0.065}{0.021} & \res{0.149}{0.055} & \res{0.086}{0.046}
& \res{0.046}{0.012} & \res{0.036}{0.018} & \res{0.099}{0.077} \\
\bottomrule
\end{tabular}
\end{adjustbox}
\endgroup
\end{table*}

\subsection{Synthetic benchmark}
\label{sec:synthetic_results}

\begin{figure*}[pos=t]
    \centering
    \includegraphics[width=\textwidth]{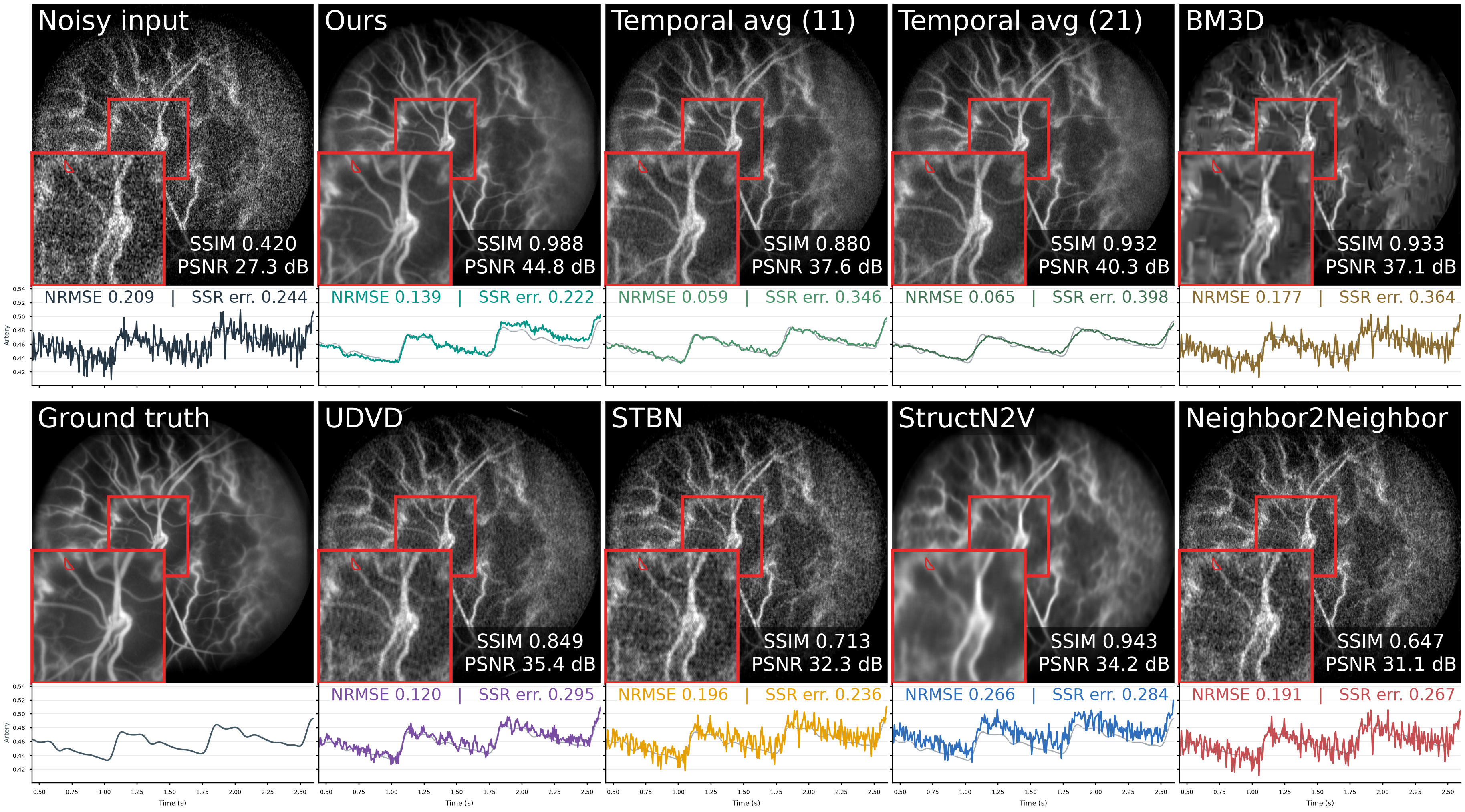}
    \caption{Synthetic Speckle-noise benchmark. Each panel shows the
    full frame, a matched arterial crop, and the mean-intensity trace
    from the highlighted segment. Image and waveform metrics use
    the known synthetic reference.}
    \label{fig:synthetic_comparison}
\end{figure*}

The proposed method ranks first for all six synthetic restoration metrics,
reaching $46.17$~dB PSNR, $0.989$ SSIM, and $23.42$~dB GT off-harmonic power
reduction. Their RF counterparts are $42.78$~dB, $0.983$, and $22.02$~dB,
respectively. It exceeds by far the denoising performances of other methods. StructN2V, Noise2Noise, UDVD, BM3D and temporal average still offer a noticeable denoising. Noise2Noise ranks second for PSNR and SSIM and their RF counterparts, while StructN2V ranks second for both off-harmonic power reduction measures. Fig. \ref{fig:synthetic_comparison} shows that StructN2V managed to remove speckle noise but heavily smooths the image, thereby poorly revealing the small vessels. Temporal average with 11-frame window better reveals weak vessels, but fails to completely remove the speckle noise. The proposed method succeeds in both of these tasks and outperforms even the temporal average with 21 frames.

Temporal averaging obtains the lowest ground-truth waveform NRMSE, and STBN ranks second. STBN and Neighbor2Neighbor obtain the two lowest systolic slope retention errors, while temporal averaging has the lowest bounded coherent beat-to-beat variation error, followed by UDVD, Blind2Unblind and BM3D. Overall, the methods that less altered the signal are STBN, Blind2Unblind and Neighbor2Neighbor, which are also the methods with the worst denoising. 
The proposed method achieves the best synthetic restoration scores but larger signal errors, especially for systolic slope retention and beat-to-beat variation. Figure \ref{fig:synthetic_comparison} shows that these results can be very different when evaluating small-segments signals, for which the noise is stronger due to less spatial averaging. Here, the proposed method retains the systolic slope better than any other method and has lower ground-truth waveform NRMSE than concurrent methods except for temporal averages, despite far stronger denoising.

\paragraph{Agreement between ground-truth and reference-free metrics.}
In Table~\ref{tab:spatiotemporal_quality}, the RF restoration metrics
preserve the GT ranking of the nine denoising methods.

The RF vascular
metrics in Table~\ref{tab:cardiac_signal_preservation} also mostly preserve
the method ranking. Agreement is strongest for harmonic-target NRMSE and coherent beat-to-beat variation errors, as they report the same ranking with almost identical values. Systolic slope retention error has some minor discrepancies: its first and second methods are swapped between GT and RF rankings, and they disagree in the no-denoising case, as shown by the noisy input metrics. A part from this, GT and RF $E_{\mathrm{SSR}}$ metrics are very close for all methods.

This strong agreement between RF and GT restoration and vascular metrics lets
us suppose that they represent good surrogate metrics for
reference-free evaluation, enabling evaluation on real $M_0$ videos.

\subsection{Evaluation on Real $M_0$ Videos}

\begin{figure*}[pos=t]
    \centering
    \includegraphics[width=\textwidth]{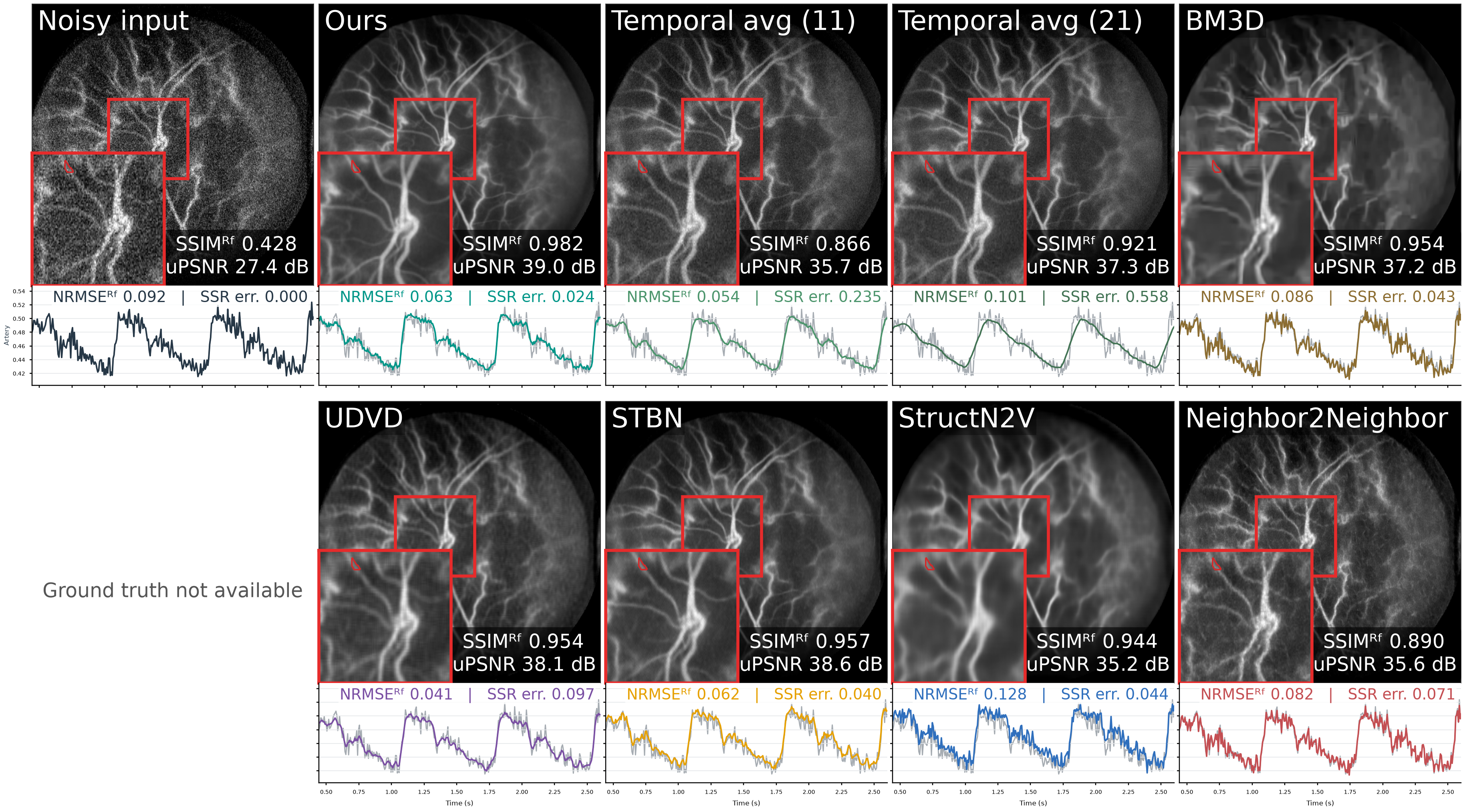}
    \caption{Real $M_0$ denoising benchmark. Each panel shows the
    full frame, a matched arterial crop, and the mean-intensity trace
    from the highlighted segment. Image and waveform are evaluated with reference-free (RF) metrics.}
    \label{fig:real_denoising_comparison}
\end{figure*}

\begin{figure*}[pos=t]
    \centering
    \includegraphics[width=\linewidth]{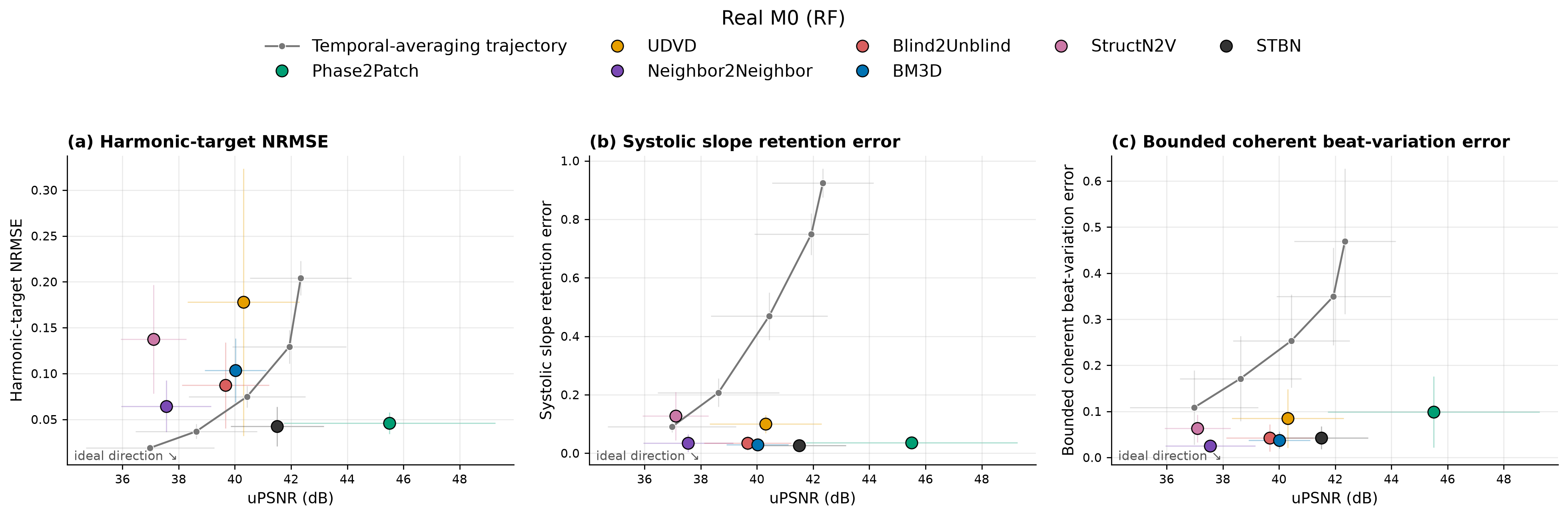}
    \caption{Trade-off between uPSNR and preservation
    of vascular temporal dynamics on seven real LDH recordings. Points and
    error bars show the mean and standard deviation across recordings. Learned
    methods use the checkpoint at 8,000 optimizer updates. The gray trajectory
    represents temporal averaging with 7, 11, 19, 35, and 67 frames. The ideal direction is
    toward the bottom right.}
    \label{fig:real_pareto}
\end{figure*}

The RF metrics are applied without modification to the seven real LDH
recordings. As shown in Table~\ref{tab:spatiotemporal_quality}, the proposed method obtains the highest uPSNR ($45.51$~dB), RF SSIM ($0.987$), and
full-video off-harmonic power reduction ($19.49$~dB). STBN ranks second for
uPSNR, while BM3D ranks second for RF SSIM, closely followed by UDVD and STBN. UDVD ranks second for off-harmonic power
reduction. Overall, all methods offered some noticeable denoising, but are greatly outperformed by Phase2Patch. Blind2Unblind and StructN2V show that spatial and temporal denoising can also differ: Blind2Unblind achieves good uPSNR but poor off-harmonic power reduction, and opposite for StructN2V. Fig.~\ref{fig:real_denoising_comparison} and denoising video on the public repository \cite{digitalholography2026phase2patch} illustrate this result, as we can see that StructN2V removes a great part of fluctuations at the cost of a lot of the image details.

The signal metrics qualify this result
(Table~\ref{tab:cardiac_signal_preservation}). 11-frame temporal average gives the lowest harmonic-target NRMSE, followed by STBN and our method, showing good waveform fidelity despite its strong denoising. But while STBN and our method manage to keep low systolic slope retention errors and coherent beat-to-beat variation errors (with STBN even ranking first for the former), temporal average has the largest errors for both. Thus, agreement with the harmonic target can coexist
with smoothing of rapid transitions and loss of differences between beats.

Figure~\ref{fig:real_pareto} makes the compromises between signal and denoising metrics explicit. Each plot shows a trade-off between uPSNR in x-axis, to maximize, and
a signal-preservation metric in y-axis, to minimize, making
the ideal direction towards the bottom-right. Methods found at the top-left of the temporal-averaging trajectory are therefore suboptimal compared to basic temporal averaging. The proposed method lies on the Pareto front in all three panels, alongside STBN. Figure \ref{fig:real_denoising_comparison} shows this qualitatively: both methods achieve good spatial denoising, but some small vessels are hardly visible and disconnected with STBN while they appear entirely with our method ; however, some signal characteristics are better preserved with STBN, like the dicrotic notch whose amplitude is slightly more reduced with our method. In comparison, the other methods either fail to propose satisfactory denoising, like Neighbor2Neighbor which retain too much noise or StructN2V, UDVD and BM3D which oversmooth the vessels, or either distort the signal when they do, like the temporal averages that smooth the signal, losing beat-to-beat variations and failing to retain the systolic slope. See also the real-data denoising video comparison on the Github repository \cite{digitalholography2026phase2patch}.

\subsection{Ablation study}
\label{sec:ablation}

\begin{figure*}[pos=t]
    \centering
    \includegraphics[width=\textwidth]{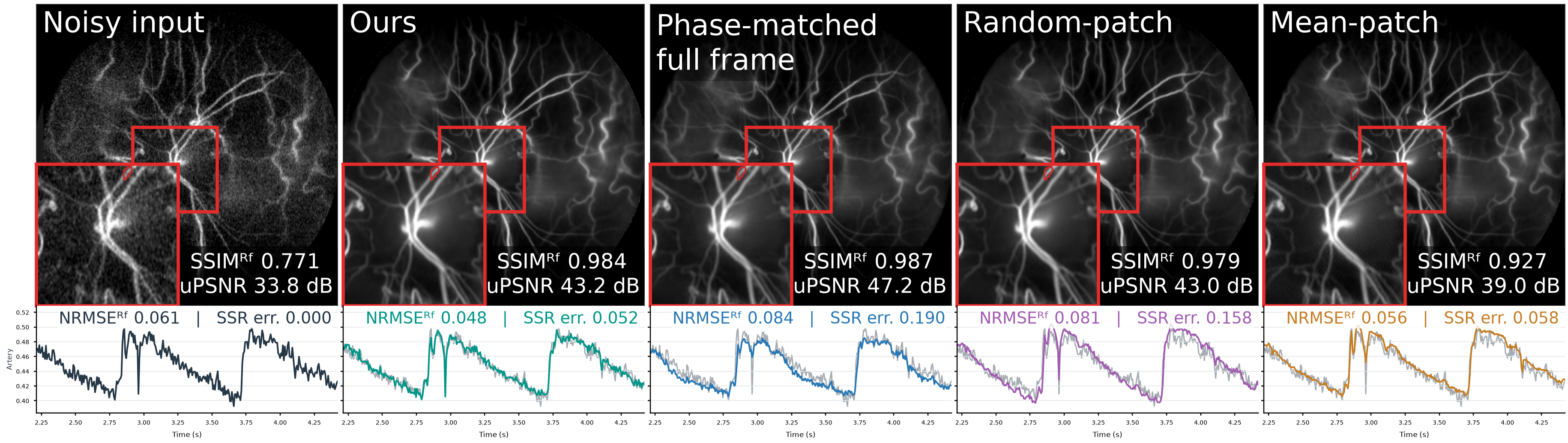}
    \caption{Ablation denoising comparison. Each panel shows the
    full frame, a matched arterial crop, and the mean-intensity trace
    from the highlighted segment. The figure is best viewed enlarged.}
    \label{fig:ablation_comparison}
\end{figure*}

\begin{table}[t]
\centering
\caption{Ablation on real $M_0$ videos. Values are reference-free means across seven recordings.
Each configuration uses the checkpoint at 8,000 optimizer updates for each
recording. In the patch-size group, every configuration replaces $32{,}768$
pixels per frame.
Bold and underlined values denote first and second place for each metric
within each group, based on unrounded means across all seven recordings.
$^{\dagger}$ uPSNR for the phase-matched full-frame variant is defined for
one recording. The estimated uMSE is negative for the other six, so this
value is excluded from the uPSNR ranking.}
\label{tab:real_ablation_rf}
\begingroup
\fontsize{8}{9}\selectfont
\setlength{\tabcolsep}{2pt}
\newcommand{\res}[1]{\ensuremath{#1}}
\newcommand{\bestres}[1]{\ensuremath{\mathbf{#1}}}
\newcommand{\secondres}[1]{\underline{\ensuremath{#1}}}
\begin{adjustbox}{max width=\columnwidth,center}
\begin{tabular}{@{}lcccccc@{}}
\toprule
& \multicolumn{3}{c}{Denoising}
& \multicolumn{3}{c}{Signal preservation} \\
\cmidrule(lr){2-4}\cmidrule(lr){5-7}
Configuration
& $\mathrm{uPSNR}$ $\uparrow$
& $\mathrm{SSIM}^{\mathrm{RF}}$ $\uparrow$
& $R_{\mathrm{off}}$ $\uparrow$
& $\mathrm{NRMSE}$ $\downarrow$
& $E_{\mathrm{SSR}}$ $\downarrow$
& $E_{\mathrm{BTV}}$ $\downarrow$ \\
\midrule
\multicolumn{7}{@{}l}{\textit{Replacement strategy}} \\
\shortstack[l]{Phase-matched full frame}
& \res{49.34}$^{\dagger}$
& \bestres{0.989}
& \bestres{20.98}
& \secondres{0.059}
& \res{0.085}
& \res{0.695} \\
\shortstack[l]{Random-frame patches}
& \bestres{45.62}
& \res{0.985}
& \res{19.09}
& \res{0.063}
& \res{0.102}
& \res{0.115} \\
Mean-filled patches
& \res{42.09}
& \res{0.959}
& \res{14.84}
& \res{0.084}
& \secondres{0.061}
& \secondres{0.108} \\
Zero-filled patches
& \res{27.59}
& \res{0.896}
& \res{15.75}
& \res{1.170}
& \res{0.395}
& \res{0.342} \\
Phase2Patch
& \secondres{45.51}
& \secondres{0.987}
& \secondres{19.49}
& \bestres{0.046}
& \bestres{0.036}
& \bestres{0.099} \\
\midrule
\multicolumn{7}{@{}l}{\textit{Patch size}} \\
$4\times4$
& \res{45.08}
& \res{0.984}
& \res{18.71}
& \bestres{0.043}
& \res{0.044}
& \res{0.103} \\
$8\times8$
& \bestres{45.53}
& \secondres{0.986}
& \res{19.24}
& \res{0.054}
& \secondres{0.043}
& \bestres{0.089} \\
$16\times16$ (chosen)
& \secondres{45.51}
& \bestres{0.987}
& \res{19.49}
& \secondres{0.046}
& \bestres{0.036}
& \res{0.099} \\
$32\times32$
& \res{44.21}
& \bestres{0.987}
& \secondres{19.92}
& \res{0.051}
& \res{0.065}
& \secondres{0.096} \\
$64\times64$
& \res{40.33}
& \bestres{0.987}
& \bestres{20.36}
& \res{0.055}
& \res{0.075}
& \res{0.119} \\
\bottomrule
\end{tabular}
\end{adjustbox}
\endgroup
\end{table}

Each part of this study changes a single design choice of the proposed method
while keeping the network architecture, the training settings and the inputs
unchanged.

\subsubsection{Effect of phase matching}
\label{sec:abl_prior}

Phase-matched patch replacement requires the cardiac phase, which relies on a manual artery segmentation and may fail in the presence of strong noise, irregular
rhythm or artifacts. We therefore also consider two simplified replacements
that do not require the phase: random-frame donor patches and mean-filled patches. In the
random-frame donor variant, each patch is filled with the co-located patch of a
randomly chosen frame; since vascular structures are assumed to remain approximately aligned after spatial registration, it provides the vascular morphology, but not the
intensity at the target phase. In the mean-filled variant, each patch is filled with its own mean intensity, which provides the intensity level but no vascular structure. These two replacements, together with the zero-filled variant, which provides no prior, are compared to evaluate the role of the prior information.
Table \ref{tab:real_ablation_rf} reports their quantitative metrics, and figure \ref{fig:ablation_comparison} enables qualitative comparison. The table shows that these measures achieve high denoising scores, but remain sub-optimal to the proposed method for every signal-preservation metrics. The figure corroborates: both methods achieve excellent spatial denoising, but either remove less temporal fluctuations when using average patches, or preserve less the systolic slope with patches from random frames. The good performances of both methods validate patch replacement and its capacity to learn the noise and the vasculature location and morphology, as well as the added-value of the phase-matched donors, which enable a less-biased estimation of the underlying signal and its noise.

\subsubsection{Effect of target-frame context}
\label{sec:abl_n2n}

\begin{figure}[pos=t]
\centering
\includegraphics[width=\linewidth]{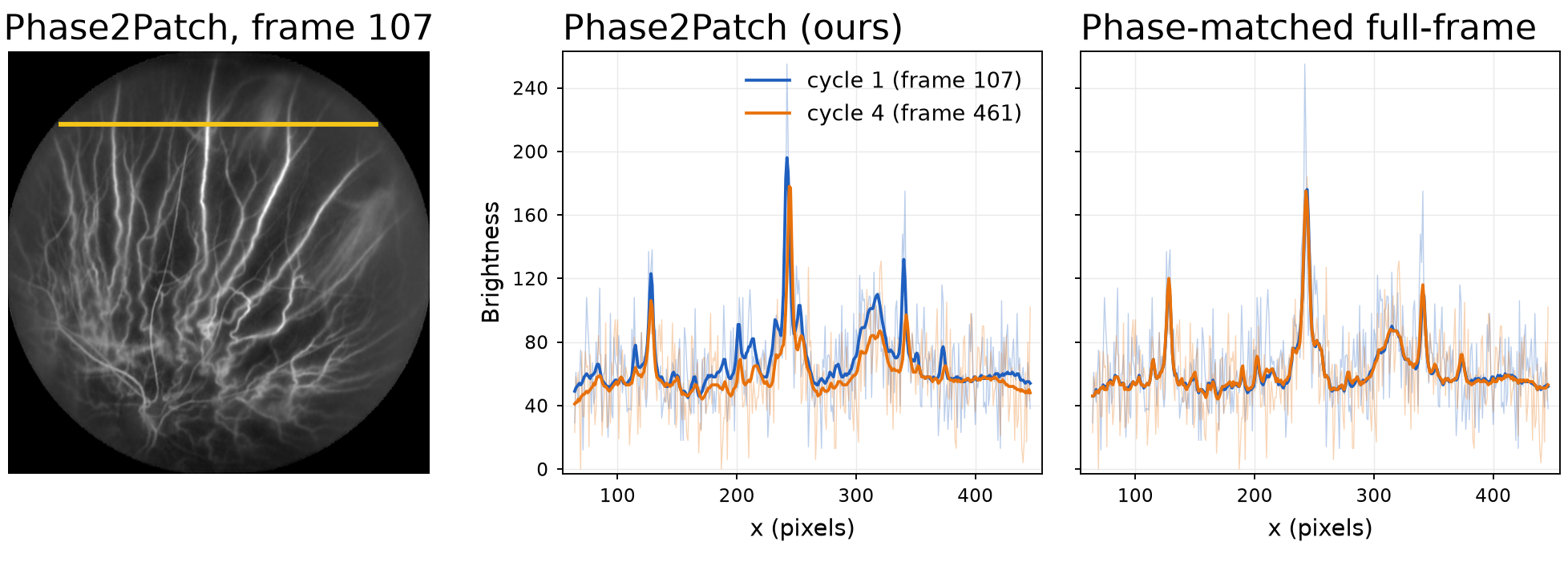}
\caption{Intensity along the yellow line in a choroid-focused measure. Left: a frame denoised
by Phase2Patch; the yellow line marks the sampled row. Right: intensity along
the yellow line after denoising by Phase2Patch and its phase-matched full-frame variant, in the systolic-peak frames of cycle~1 (blue) and cycle~4 (orange). Faint curves: original frames before denoising.}
\label{fig:profile_ablation}
\end{figure}

To test the role of the target-frame context, we replace the donor patches and the surrounding context with a phase-matched full frame. This phase-matched full-frame variant uses a Noise2Noise-style objective with paired frames from different cardiac cycles. According to eq.~\ref{eq:optimal_components}, if the beat-specific variations at the matched phase are weakly predictable across cycles, i.e. the expectation of the beat-specific variation knowing the input equals 0, then the full-frame objective should favour the signal shared across cycles. To verify, we report the denoising and signal preservation metrics in Table \ref{tab:real_ablation_rf}, and Figure \ref{fig:ablation_comparison} demonstrate the denoising on a real $M_0$ video. The full-frame variant achieves higher reference-free SSIM and off-harmonic power reduction than Phase2Patch. But the signal preservation metrics reveal that it distorts the signal, by making all cycles tend to a uniform cycle. It is highlighted by its very high coherent beat-to-beat variation error of 0.695, which shows that a great amount of genuine physiological variations were removed. It can also be seen on the signal plotted in Figure~\ref{fig:ablation_comparison}, where the beat-specific fluctuations almost disappear. This is especially noticeable for the outlier around 3s, as well as for the small peak at the start of the systolic peak, around 2.9s. Overall, the denoised trace is worse at fitting the original trace, as it can be observed in the subplot and generalized by its greater harmonic-target NRMSE in Table \ref{tab:real_ablation_rf}. Finally, figure \ref{fig:profile_ablation} demonstrates the same effect spatially, showing that the intensity profiles of vessels become almost identical across cycles, while they still kept variations with the phase-matched donor patches. For some measures, this even invalidates the uPSNR metric ; as the denoised frame tends toward the shared-signal cycle frame, its MSE with the other cycle frames ends up smaller than the correction term, resulting in a negative uMSE.

\subsubsection{Patch size}
\label{sec:abl_block}

Now, we investigate on the optimal patch size. Table \ref{tab:real_ablation_rf} shows the performance of $4\times4$, $8\times8$, $16\times16$, $32\times32$ and $64\times64$ patches. All variants replace the same number of pixels in each image (representing 20\% of the total area), so the number of patches vary depending on their size.

Off-harmonic power reduction increases with patch size, from
$18.71$~dB for $4\times4$ patches to $20.36$~dB for $64\times64$
patches. The other metrics favour different sizes. The $4\times4$
patches give the lowest harmonic-target NRMSE, the $8\times8$ patches
give the highest uPSNR and the lowest coherent beat-to-beat variation
error, and the $16\times16$, $32\times32$ and $64\times64$ patches give the highest RF SSIM.
Increasing the patch size from $32\times32$ to $64\times64$ improves
off-harmonic power reduction, keeps $\mathrm{SSIM^RF}$ intact and worsens the other four mean scores.

One possible explanation is that pixels in smaller patches tend to
remain closer to intact target-frame context. This context can help
recover changes specific to the current beat, and it can also reveal
part of the target noise when nearby pixels share correlated speckle.
Larger patches place more pixels far from that context and fill a
larger contiguous region with information from another beat, which
may make target-specific variations harder to recover.

We therefore retain 128 $16\times16$ patches as a compromise. This
configuration gives the lowest systolic slope retention error and highest $\mathrm{SSIM^RF}$, and ranks
second in uPSNR and harmonic-target NRMSE.

\section{Discussion}
\label{sec:discussion}

To our knowledge, this work is the first joint evaluation of denoising and preservation of specific vascular waveform features, and the first unsupervised denoising of rendered power Doppler videos of the choroid and retina. This novelty represents a great part of the added-value of this paper, but it is also the reason of several flaws of our evaluation framework, that we want to discuss.

To begin with, although helpful, the synthetic benchmark is far from being a reliable reproduction of real $M_0$ video, and the controlled speckle model seems to poorly correspond to the real noise, as shown by the worse results of most methods in the synthetic experiment. Still, it suggests that Phase2Patch, which had equivalent results in both synthetic and real data experiments, is a reliable self-supervised denoising method of quasi-periodic videos subjected to strong speckle noise.

Second, our evaluation metrics rely on several assumptions and
approximations. Phase-matched uPSNR uses frames from different beats
at the same cardiac phase to approximate repeated observations of a
shared signal. Genuine differences between beats can therefore
contribute to the noise correction. The full-frame ablation illustrates
this limitation, with negative estimated uMSE in six of seven
recordings. The $\mathrm{SSIM}^{\mathrm{RF}}$ uses the temporal mean
of the noisy video as its reference, so a high score can coexist with
attenuated vessel-intensity fluctuations. Off-harmonic power reduction
uses fixed bands around the cardiac harmonics and can count the removal
of physiological fluctuations outside these bands as noise reduction.
Harmonic-target NRMSE similarly uses an approximate reference. Its
cycle-wise construction can retain differences between beats, but it
can also retain noise at the selected harmonics and omit genuine
components outside them.
For systolic slope retention, we filter the noisy trace to locate
the transition and fit the slope to the unfiltered trace. Residual
outliers can affect the fit, and the relative error becomes sensitive
when the reference slope is weak. Coherent beat-to-beat variation
error reduces the contribution of spatially uncorrelated noise by
focusing on changes shared across vessel segments. It can miss
variations confined to individual segments and becomes sensitive when
the reference coherence is weak.
Although all these limits are real, these reference-free metrics still show good agreement with their ground-truth counterparts, and allow to reveal the tradeoff between denoising and preservation of the vascular hemodynamic.

Now, we discuss the Phase2Patch method. The full-frame ablation illustrates how the use of cardiac
quasi-periodicity affects what is preserved during denoising
(Table~\ref{tab:real_ablation_rf}). With no beat-specific component in the inputs during training, the model learns to recover the  phase-locked underlying signal, removing beat-to-beat variations. The higher off-harmonic power
reduction and larger coherent beat-to-beat variation error of the
full-frame variant are consistent with this explanation. In Phase2Patch,
the donor patches provide information about the periodic signal, and
the surrounding pixels come from the same beat as the training target.
They can help recover beat-specific changes that are also visible
nearby. Changes confined to a small vessel can still be hard to retain.

Phase matching relies on manual arterial delineation, identifiable
cardiac cycles, and adequate spatial alignment. Strong noise,
irregular rhythm, and artifacts can impair phase estimation, and
residual misregistration can shift donor patches away from the target
anatomy. The same principle may apply to other registered, time-resolved recordings with quasi-periodic signals, such as optical
coherence tomography angiography~\cite{spaide2018octa} and Doppler
ultrasound~\cite{demene2015clutter}. Phase2Patch trains a separate model
from scratch on each recording. Across the seven real benchmark runs,
8,000 optimizer updates took about 6.5 minutes per recording, and inference took 3.4 seconds. A practical next step is to lower this training time to enable fast and convenient clinical usage, with the ultimate goal of enabling real-time denoising without distortion of vascular signals.

\section{Conclusion}
\label{sec:conclusion}

This paper proposes Phase2Patch, a method that leverages cardiac quasi-periodicity to denoise registered LDH videos without clean references. It adapts the Noise2Noise approach by selecting phase-matched frames from different cycles as surrogates for noisy pairs, and combines it with the blindspot denoising approach, by replacing target patches in the noisy frame with patches from the donor frames. By combining the vascular and signal priors of the phase-matched frames with the target-frame context, it achieves excellent denoising.

But image restoration with destruction of the arterial and venous signals would hinder any subsequent waveform analysis, and would only serve visualization purposes. Therefore, we quantitatively evaluate the trade-off between its spatiotemporal restoration and cardiac waveform preservation, using reference-free metrics shown to match full-reference metrics in a synthetic experiment, and designed to target specific characteristics such as the retention of the systolic slope and the preservation of beat-to-beat variations. Results show that Phase2Patch outperforms other methods both in the synthetic experiment and with real $M_0$ videos, as it is the only one achieving strong spatio-temporal denoising, at the cost of very small signal distortion. Qualitative observations show that Phase2Patch better reveals small vessels and recovers vessel-edge contrast, without the typical smoothing of the vascular pulse that happens with temporal averaging.

To enable clinical usage, the pretrained model will be added to the open-source software \textit{DopplerView}~\cite{dopplerview}, enabling self-supervised finetuning and denoising. Future work should test whether Phase2Patch improves the repeatability of local hemodynamic measurements in repeated acquisitions, and whether it could provide a reliable basis for the extraction of new biomarkers.

This paper presents the first denoising method of LDH rendered videos of the retina and the choroid. Unlike other digital holography denoising methods, which aim at improving individual amplitude and phase reconstructions, Phase2Patch processes already rendered and time-transformed holograms. This denoising leverages no LDH specificity ; it is based on the quasi-periodicity of the cardiac signal, and the identifiability of the systolic peaks. Therefore, although Phase2Patch was designed for retinal and choroidal LDH rendered videos, it should be suited for any pseudo-periodic registered videos with identifiable recurrent features. In particular, future work should test its applicability to other imaging modalities that resolve cardiac blood-flow
dynamics, such as laser speckle flowgraphy~\cite{enomoto2021characterizationupstroke}
and time-resolved Doppler OCT~\cite{takizawa2021retinalupstroke}.

\section{Data and code availability}

The dataset is public on
Zenodo~\cite{dubosc2026phase2patchdata}.

The Phase2Patch implementation and benchmark scripts are available on a public Github repository~\cite{digitalholography2026phase2patch}.

\section{Declaration of generative AI and AI-assisted technologies in the manuscript preparation process.}
ChatGPT (OpenAI) was used for editorial assistance, including suggestions on
organization, phrasing, and clarity. The authors reviewed the AI-assisted text and
verified the citations against the original sources.
ChatGPT and Claude (Anthropic) were also used as development and programming helping tools. They were used for benchmark scheduling, plots, figures and tests. They were also used to clean up the code and transfer the selected methods from our private development repository to the open-source repository.

\bibliographystyle{model1-num-names}
\bibliography{refs}

\end{document}